\documentclass[11pt,letterpaper]{article}
\usepackage[margin=1in]{geometry}
\usepackage{times}
\usepackage[hyphens]{url}
\usepackage{graphicx}
\usepackage{natbib}
\usepackage{caption}
\usepackage{booktabs}
\usepackage{amsmath}
\usepackage[hidelinks]{hyperref}
\title{ Superposition and Adversarial Robustness Under Controlled Scale}
\author{
  Indranil Das$^{1,*}$ \qquad Ashlesha Chaudhari$^{2,*}$ \qquad Umamaheswar Edara$^{3,*}$ \qquad Monica Spisar$^{4}$\\[6pt]
  \small $^1$Department of Physics and Illinois Center for Advanced Studies of the Universe,\\
  \small University of Illinois Urbana-Champaign\\
  \small $^2$Department of Computer Science, Boston University \qquad $^3$VIRE Inc. \qquad $^4$Independent Researcher\\[4pt]
  \small $^*$Equal contribution.
}
\date{}

\begin{document}

\maketitle

\begin{abstract}

Two published measures disagree on how adversarial training affects superposition, one finding that it falls and the other that it rises; each is used to judge the degree to which robust models are interpretable.
Since adversarial training changes the size of weights and activations, and the weight measures and the effective count respond to size by construction, we investigate the role of scale, with a global rescale of activations to a common norm and a preregistered decision rule.
In a toy model, a weight penalty that shrinks the weights as much as adversarial training does is at least as robust on the registered normalized vulnerability score (on absolute attacked error, adversarial training is slightly more robust), so the fall of both weight measures is a scale artifact by the registered rule: on that score, it comes with no robustness gain beyond what shrinking the weights gives; on twenty CIFAR-10 ResNet-18s, the effective feature count still rises under the rescale, with its slope reduced by only 9.5\%, and the normalized TopK error also rises, opposite to its published fall.
By the registered rule, the fall of the toy's weight measures is thus a scale artifact, while the scale explanation fails for the rise in the effective count, which reads breadth of activity rather than stored features. The TopK error falls on released ImageNet ResNet-18s (preliminary, one model per $\epsilon$), so the disagreement may depend on the model set rather than the measure, though task, architecture and attack all differ between the model sets. Activation measures should be reported with and without the rescale.

\end{abstract}

\section{Introduction}

\begin{figure}[t]
  \centering
  \includegraphics[width=0.6\linewidth]{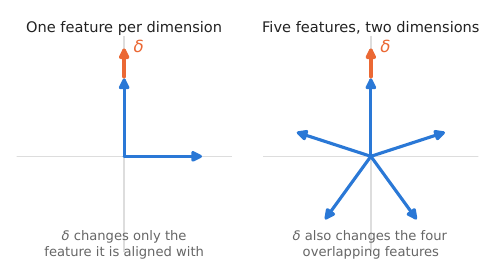} %
  \caption{Why superposition is thought to make networks vulnerable. Left: with one feature per dimension, a small
  perturbation $\delta$ aligned with one feature changes only that feature's readout. Right: when five features share
  two dimensions, $\delta$ also changes the readouts of the overlapping features. Published measures disagree on whether
  adversarial training reduces superposition \citep{gorton2025adversarial,bereska2025superposition}.}
  \label{fig:intuition}
\end{figure}

\begin{figure}[t]
  \centering
  \includegraphics[width=0.6\linewidth]{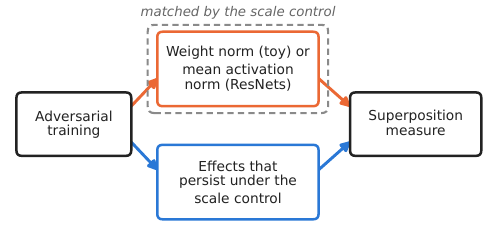} %
  \caption{Two paths by which adversarial training can change a superposition measure: (1) through overall scale, to
  which the weight measures and the effective count respond by construction (the weight norm in the toy, the global mean activation norm in the
  ResNets), or (2) through effects that persist under the scale control. The scale control (dashed outline) matches
  overall scale: for the ResNets, a global rescale of activations to a common mean norm; for the toy, a separately
  trained arm whose weight penalty shrinks the weights as much as adversarial training does. A change that persists
  under the control is not explained by overall scale; feature-sharing geometry is one possible source, which this
  control does not test.}
  \label{fig:paths}
\end{figure}

Two recent papers measure how adversarial training changes superposition, arriving at different conclusions (Figure~\ref{fig:intuition}). \citet{gorton2025adversarial} find that it reduces superposition, in a toy model's weights and in the reconstruction error of sparse autoencoders on adversarially trained ImageNet ResNets. \citet{bereska2025superposition} find that it raises the effective number of features that CIFAR-10 ResNet-18s represent. A 2026 survey lists the disagreement as open \citep{survey2026superposition}. The answer matters for deployment, as these readings are used to judge models: a recent study measures representational simplicity by how well sparse autoencoders decompose a network, and finds an adversarially trained GPT-2 Small simpler by that measure \citep{elimadi2026representational}. %

The two studies measure superposition differently. \citet{gorton2025adversarial} train the toy model of \citet{elhage2022toy}, in which sparse features are compressed into fewer hidden dimensions, and read superposition from its weights: features per dimension, $\|W\|_F^2/m$, and the mean squared dot product between feature directions; adversarial training lowers both. On ImageNet ResNets they fit TopK sparse autoencoders, which reconstruct each activation from a fixed number of learned directions, and find that the normalized reconstruction error falls with adversarial training, which they read as less superposition. \citet{bereska2025superposition} fit $\ell_1$ sparse autoencoders to the activations of CIFAR-10 ResNet-18s adversarially trained at several attack radii and compute an effective feature count, the exponential of the entropy of the units' shares of total activity; the count rises with the radius, which they read as more superposition. %

Adversarial training also changes the size of weights and activations: it shrinks the toy's weights, and it enlarges the deepest-stage activations of Bereska et al.'s CIFAR-10 models 1.27 times on clean inputs. %
The weight measures and the effective count respond to size by construction, and finite TopK fits need not be invariant to it, so scale is a candidate for potentially resolving the disagreement (Figure~\ref{fig:paths}). We add a control that holds scale fixed, a global rescale of each model's activations to a common norm, and we preregistered a decision rule that assigns each measure an outcome from its response with and without the control. Our contributions:
\begin{itemize}
  \item A scale control for activation-based superposition measures, with a registered outcome for each measure.
  \item In the toy model, a weight penalty that shrinks the weights as much as adversarial training does is at least as robust on the registered normalized vulnerability score (on absolute attacked error, adversarial training is slightly more robust), so on that score both weight measures' fall under adversarial training comes with no robustness gain beyond what shrinkage gives: both are scale artifacts by the registered rule. %
  \item On twenty CIFAR-10 ResNet-18s, the effective count's rise with training $\epsilon$, the radius of the attacks used in adversarial training, remains under the scale control: the rescale reduces slope by 9.5\%. %
  By the registered rule, the scale explanation fails for the count if its rise remains under the rescale, so it fails. The count failed its registered validation as a count of stored features in the toy (Spearman 0.551 against a threshold of 0.9; appendix, ``The effective count in the toy''), so this result concerns the published measure, which reads how widely activity spreads, and does not by itself show a change in superposition. %
  \item On the same models, the normalized TopK error rises with $\epsilon$, opposite to the published direction, and 150-epoch refits of the $\epsilon = 0$ and $\epsilon = 0.03$ models keep that direction. %
\end{itemize}
By the registered rule, therefore, the fall of the toy's weight measures is a scale artifact, while the scale explanation fails for the effective count's rise. Furthermore, in Bereska et al.'s setting, the two measures do not produce the published disagreement: both rise with $\epsilon$. On released ImageNet ResNet-18s, the TopK error instead falls (preliminary, one model per $\epsilon$), which suggests that the disagreement may depend on the model set rather than the measure. The model sets differ in task, architecture and attack, and these results do not say which difference matters. %

\section{Measures and the Scale Control}
The measures respond differently to scale. For a toy encoder $W$ with hidden width $m$, features per dimension (FPD), $\|W\|_F^2/m$, scales as $t^2$ under $W\mapsto tW$; squared-dot interference scales as $t^4$. The effective count is $C=\exp(-\sum_j p_j\log p_j)$, where $p_j$ is unit $j$'s share of total absolute sparse-autoencoder (SAE) activity. For the implemented tied-weight ReLU SAE, with no decoder bias and averaged squared-error plus averaged $\ell_1$ loss,
\[
 L_\lambda(V,cb;cX)=c^2 L_{\lambda/c}(V,b;X),\quad c>0.
\]
Thus activity shares, and the count, agree at corresponding solutions. This is the premise of a registered test of the count's response to scale, not a guarantee that separate Adam fits reach corresponding solutions.

Normalized TopK error, the reconstruction error of a TopK sparse autoencoder \citep{gao2024scaling}, divides squared reconstruction error by centered activation energy. Its objective is invariant under global scaling at corresponding parameters; finite-budget optimization need not preserve that correspondence. Per-channel standardization, unlike a global rescale, can change angles.

Our control matches each model's mean activation norm to the standard models' mean using one scalar, preserving angles. The count averages clean-input and own-training-attack fits; TopK uses clean inputs, with $k=16$ in the primary. Values in the published condition, $P$, and under rescaling, $G$, are each normalized by their own standard-model mean. Least-squares slopes across training $\epsilon$ give $R_P$, $R_G$, and the paired slope $\Delta$ of $P-G$, with 95\% $t$ intervals.

The rule was registered before any adversarially trained model was measured. If $R_P$ does not support the published sign, the outcome is \emph{not reproduced}. Otherwise, a retained sign in $R_G$ gives \emph{remains}; if the sign is not retained, a supported $\Delta$ gives \emph{changes under the control}, and an unresolved controlled sign without a supported change gives \emph{inconclusive}. The scale explanation fails for the count if its rise is reproduced and remains after rescaling. For the toy, a weight-penalty arm matched on FPD tests whether norm reduction reproduces the adversarial arm's robustness.

\section{The Toy Model}

We test the scale explanation first where the geometry is known: the toy model of \citet{gorton2025adversarial}, which follows \citet{elhage2022toy}, with 100 sparse features in 20 hidden dimensions, 30 sparsities, and ten restarts per sparsity. %
Beside the standard and adversarial arms, we train a weight-penalty arm: standard training plus a penalty on $\|W\|_F^2$, tuned at each sparsity so that its features-per-dimension (FPD) matches the adversarial arm's. It sees no attack in training. %

\begin{figure}[t]
  \centering
  \includegraphics[width=0.55\linewidth]{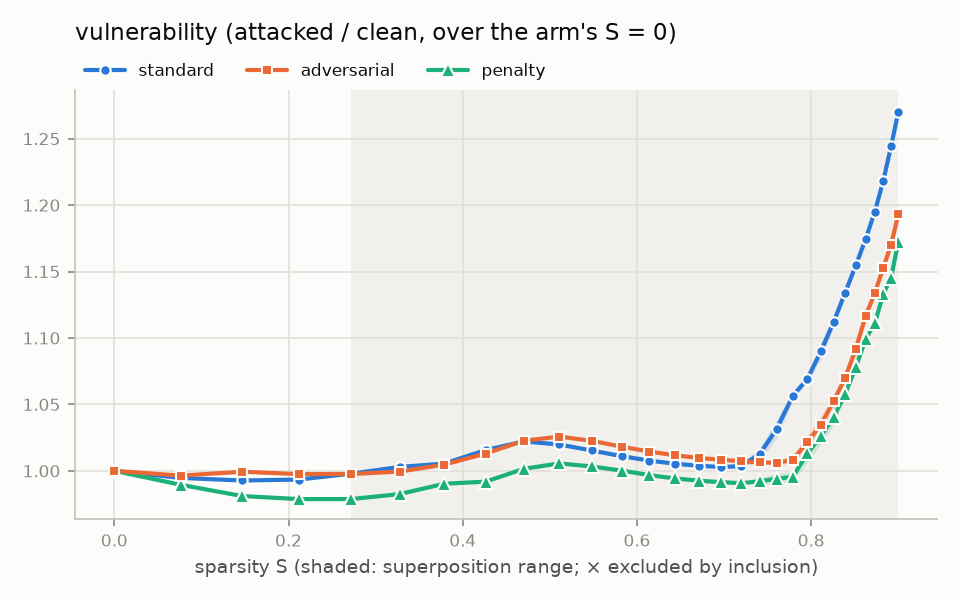}
  \caption{Toy model: with FPD matched to the adversarial arm, the weight-penalty arm has the lowest mean normalized vulnerability at every sparsity in superposition (shaded). Means over ten restarts, with a band of one standard deviation.}
  \label{fig:toy}
\end{figure}

Adversarial training lowers FPD by $0.4155$ $[0.4092, 0.4217]$ and squared-dot interference by $0.00411$ $[0.00403, 0.00419]$, as published (differences averaged over the 26 sparsities in superposition, Welch 95\% intervals across restarts). %
Vulnerability is the ratio of attacked to clean reconstruction error under a one-step $\ell_2$ gradient attack of radius 0.1 times the mean input norm, relative to the same arm's at sparsity zero. %
The penalty arm is less vulnerable than the standard arm, by $0.0422$ $[0.0414, 0.0430]$, while the adversarial arm is not less vulnerable than the penalty arm: its vulnerability is higher by $0.0167$ $[0.0159, 0.0176]$. %
On the registered normalized vulnerability score, the matched penalty arm performs better than the adversarial arm, so both weight measures meet the registered scale-artifact rule (Figure~\ref{fig:toy}). The label does not say that the fall comes from scale alone, or that adversarial training leaves the geometry of the weights unchanged. Beside the outcome, the registered rule reports interference at fixed energy, the squared-dot interference divided by the square of the mean squared column norm, which does not change when the weights are scaled: adversarial training lowers it by $0.00014$ $[0.00005, 0.00023]$ more than the penalty does, while storing $0.78$ $[0.51, 1.06]$ fewer features (columns of norm at least 0.5). Adversarial training therefore changes the weights beyond their size; because the stored counts differ, the rule does not separate a change in the arrangement of features from the dropped features.

The ordering depends on the robustness readout. A replay from the saved readouts of the same 26 sparsities, averaged within each of ten restarts, gives absolute attacked error $0.053967$ for adversarial training and $0.054172$ for the penalty arm: adversarial minus penalty is $-0.000205$ (95\% Welch interval $[-0.000246,\allowbreak -0.000165]$). Absolute attacked error therefore favors adversarial training, whereas the registered normalized score favors the penalty arm. These intervals use the existing unpaired Welch convention and do not model shared-seed covariance; the saved one-step attack does not establish robustness to stronger attacks. The registered outcomes are unchanged.

\section{Adversarially Trained ResNets}

\label{sec:resnets}

\begin{figure}[t]
  \centering
  \includegraphics[width=\linewidth]{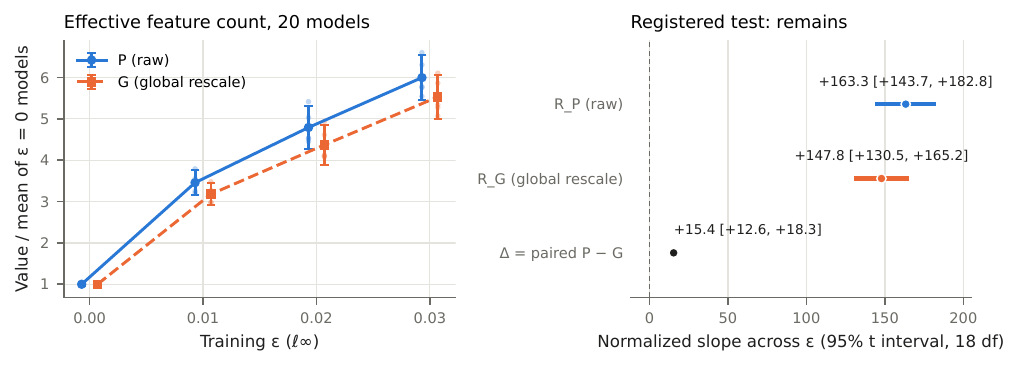} %
  \caption{CIFAR-10 ResNet-18s, \texttt{layer4.1}, 20 models: the effective count against training $\epsilon$, raw ($P$) and
  globally rescaled ($G$), each divided by the mean of the five $\epsilon = 0$ models. Left: five-model means with 95\% $t$
  intervals; faint points are single models. Right: the registered slopes with 95\% $t$ intervals (18 df). Registered
  outcome: the rise \emph{remains} under the rescale. $P$ and $G$ are two readings of the same models, so they are
  compared by the paired difference $\Delta = +15.4$ [$+12.6$, $+18.3$], which excludes zero: every adversarially trained
  model's $G$ lies below its $P$, and the rescale removes $\Delta/R_P = 9.5\%$ of the slope.}
  \label{fig:count}
\end{figure}

\begin{figure}[t]
  \centering
  \includegraphics[width=\linewidth]{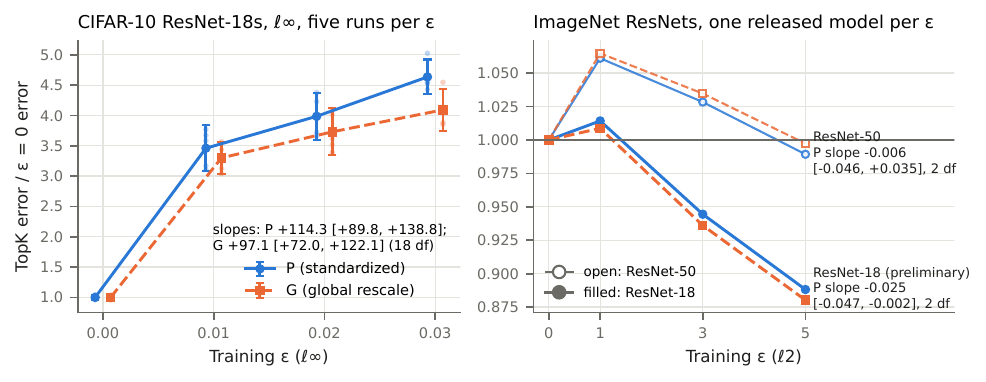} %
  \caption{The TopK error ($k = 16$) against training $\epsilon$, each series divided by its $\epsilon = 0$ value, as
  published (standardized, $P$, solid) and globally rescaled ($G$, dashed). Left: CIFAR-10 ResNet-18s under $\ell_\infty$
  training, five-model means with 95\% $t$ intervals; faint points are single models. Right: the released ImageNet
  ResNet-50s (open markers) and ResNet-18s (filled, preliminary) under $\ell_2$ training, one model per $\epsilon$, on one
  shared vertical scale, with $P$'s slope and its 95\% interval on 2 df. The two panels have different vertical scales. In
  absolute terms, the standardized error rises from 0.020 to 0.094 on the CIFAR-10 models and falls from 0.257 to 0.229
  on the ImageNet ResNet-18s.}
  \label{fig:topk}
\end{figure}

\paragraph{Setup.} In Bereska et al.'s setting, we train CIFAR-10 ResNet-18s with the public pipeline at $\ell_\infty$
$\epsilon \in \{0, 0.01, 0.02, 0.03\}$, five runs per $\epsilon$, with its PGD-10 training attack \citep{madry2018towards}, and measure the
deepest residual stage (\texttt{layer4.1}) on 10{,}000 test images. %
Each measure is computed under its published condition ($P$) and with every model's activations rescaled to the
$\epsilon = 0$ models' mean norm ($G$); the preregistered rule compares their slopes on $\epsilon$, each normalized
by its $\epsilon = 0$ mean.

\paragraph{The count.} The effective feature count rises with $\epsilon$, and the rise remains under the global
rescale (Figure~\ref{fig:count}): $R_P = +163.3$ [$+143.7$, $+182.8$] and $R_G = +147.8$ [$+130.5$, $+165.2$], with
the slope of their per-model difference $\Delta = +15.4$ [$+12.6$, $+18.3$] (95\% $t$, 18 df). %
The specified global rescale reduces the normalized slope by 9.5\% (share $\Delta/R_P = 0.095$), although the robust
models' activations are 27\% larger (norm ratio 1.27). %

\paragraph{Scale's share.} Scale does move the count: multiplying one $\epsilon = 0$ model's activations by
$c \in \{0.5, 1, 2, 4\}$ raises it from 35.4 to 104.0, and at each $c$ it matches the count at penalty $\lambda/c$
within 2.2\%, as a fixed $\ell_1$ penalty predicts. %
Read on this curve at the norm ratio between the $\epsilon = 0.03$ and $\epsilon = 0$ models of the first three runs (1.25), scale alone predicts a change of $+6.5$ in the clean-input count,
against an observed $+258.8$: 2.5\% of the observed rise, by this one-model clean-input calibration. %
The rise is not carried by the activations' mean either: with each channel's mean removed before fitting, the
normalized slope falls from 163.3 to 121.9 but stays positive (paired difference $-41.4$ [$-47.9$, $-34.9$]), an
exploratory comparison. %

\paragraph{The TopK error.} The TopK error ($k = 16$, standardized) rises with $\epsilon$, $R_P = +114.3$
[$+89.8$, $+138.8$], against its published fall, so its published direction is not reproduced. %
Its 50-epoch fits are least converged at $\epsilon = 0$; 150-epoch refits of the $\epsilon = 0$ and $\epsilon = 0.03$
models keep the sign and widen the rise, so in these refits the outcome is the same at 150 epochs as at 50. %

\paragraph{ImageNet models, preliminary.} Gorton and Lewis's text names ResNet-18, but the stage widths they report are
ResNet-50's, so we measure the released robust ImageNet models of both \citep{salman2020adversarially}, at the deepest stage, one pretrained network per
$\ell_2$ $\epsilon \in \{0, 1, 3, 5\}$. %
The ResNet-50s are robust as labeled: under 20-step $\ell_2$ PGD at $\epsilon = 5$, accuracy rises from 0.03\% to
29.36\% while clean accuracy falls from 76.22\% to 56.67\%. %
Their standardized TopK error falls about 1\% from $\epsilon = 0$ to 5 (0.1992 to 0.1971), is highest at
$\epsilon = 1$, and shows no trend across the four models; their fits needed no refit. %
On the ResNet-18s, the TopK error falls from 0.257 to 0.229 (about 11\%), and the fall remains under the global rescale:
$R_P = -0.0249$ [$-0.0473$, $-0.0025$], $R_G = -0.0263$ [$-0.0463$, $-0.0063$]; the count shows no trend,
$R_P = +0.0002$ [$-0.0220$, $+0.0224$]. %
The TopK error's direction thus differs between the CIFAR-10 models, where it rises, and the ResNet-18s, where it falls, each
interval excluding zero (Figure~\ref{fig:topk}). No rule for comparing series was fixed before the ResNet-18s were measured, so we report the difference in direction
as an observation, without a statistical test. Both series are preliminary: one model per $\epsilon$, one stage, and intervals with 2 degrees of
freedom. %

\section{Discussion and Limitations}
By the registered rule, the toy's weight-measure fall is a scale artifact, while the scale explanation fails for the effective-count increase on the CIFAR-10 models. The count responds to activation scale through its SAE objective, yet its rise survives the global rescale, the penalty-form sensitivity, and two exploratory checks: mean removal, and a restriction to clean inputs, which removes the attacked inputs' dependence on $\epsilon$. Mean removal excludes an explanation based solely on the activation mean; it does not identify a unique geometric cause or validate the count as an inventory of stored features. The paper's three percentages measure different things: the global rescale reduces the count's normalized slope by 9.5\% at the registered penalty (exploratory 95\% bootstrap interval [8.6\%, 10.4\%], resampling models within each $\epsilon$) and by 27.0\% at the penalty form of Bereska et al.'s paper (twelve models), and rescaling one standard model's activations by the norm ratio of the first three runs (1.25) changes its count by 2.5\% of the observed rise. Each is specific to its control and setting; none bounds scale's causal contribution in general.

On the same CIFAR-10 models, both the count and TopK error rise. The 150-epoch refits preserve that direction, so the two instruments alone do not produce the published disagreement in this common setting. The preliminary ImageNet ResNet-18 series instead has a TopK fall that survives rescaling; ResNet-50 shows no supported trend. This contrast is an observation: no rule for comparing series was fixed before the ResNet-18s were measured. Task, architecture, and attack norm vary between the published model families, so these results do not isolate which causes their different responses.

Our scope is five training runs per $\epsilon$ in one CIFAR-10 setting and one pretrained network per $\epsilon$ in each ImageNet series, at the deepest stage; the ImageNet trend intervals have only two degrees of freedom. The ResNets also have no arm that reaches the adversarial models' activation norms without adversarial training, such as training with weight decay or noise augmentation, so the global rescale controls scale only at measurement and the toy's weight-penalty arm has no ResNet counterpart. We leave such an arm to future work. Related work shows that attacks exploit interference between features in superposition \citep{stevinson2025adversarial}; whether that interference costs robustness once weight size is held fixed is not tested here. No readout here establishes a universal relationship between superposition and robustness.

We recommend that model comparisons report activation measures both as published and after rescaling every model's activations to a common size, and compare weight measures against a model trained with a weight penalty that shrinks its weights equally. The effective count is best read as how widely activity spreads across an autoencoder's units over a dataset, not as a count of the features a network stores.

\section*{Author Contributions}
I.D. developed the exact analysis of when sharing dimensions costs robustness and the constructed cases, wrote the preregistration's final wording, and trained every adversarially trained CIFAR-10 model on NCSA, with the standard-model platform controls and their verification. I.D. also diagnosed the count's toy validation failure, ran the energy-matched detection readouts, the mean-removal and penalty-form analyses, the second check of the toy outcomes and the ImageNet ResNet-18 series, and wrote the measures and discussion sections and the claims map.

A.C. built the pipeline on Bereska et al.'s code, trained the standard ($\epsilon = 0$) CIFAR-10 models, built the launch kit for the adversarial runs, and determined from Gorton and Lewis's reported stage widths that their network is a ResNet-50. A.C. built the count autoencoder and the comparison statistic, measured both measures on all twenty CIFAR-10 models, and computed the primary result at three and five runs and its NCSA baseline. A.C. also ran the count's response to scale and its calibration, the manipulation check and the robustness readouts, built the ImageNet subset, measured the ImageNet ResNet-50s, and wrote the section on adversarially trained ResNets with its figures.

U.E. wrote the decision rule's implementation and the normalized TopK error, with their tests and the TopK stopping check, and built the toy model's three training arms, their readouts and the toy outcomes. U.E. also second-checked every primary number, the TopK fits' convergence, including the 150-epoch refits, and the robustness readouts, and wrote the introduction, the toy section and the abstract.

M.S. proposed the study's framing around the published disagreement and the scale control, shaped its design and analysis plan, reviewed results, and supervised the research.

\section*{Acknowledgments}
This work made use of the Illinois Campus Cluster, which is operated by the Illinois Campus Cluster Program (ICCP)
and the National Center for Supercomputing Applications (NCSA) and which is supported by funds from the University
of Illinois at Urbana-Champaign. This work also used compute resources from VIRE Inc.

\bibliography{references}

\begin{thebibliography}{9}
\providecommand{\natexlab}[1]{#1}

\bibitem[{Bereska et~al.(2025)Bereska, Tzifa-Kratira, Samavi, and
  Gavves}]{bereska2025superposition}
Bereska, L.; Tzifa-Kratira, Z.; Samavi, R.; and Gavves, E. 2025.
\newblock Superposition as Lossy Compression: Measure with Sparse Autoencoders
  and Connect to Adversarial Vulnerability.
\newblock \emph{Transactions on Machine Learning Research}.

\bibitem[{Elhage et~al.(2022)Elhage, Hume, Olsson, Schiefer, Henighan, Kravec,
  Hatfield-Dodds, Lasenby, Drain, Chen, Grosse, McCandlish, Kaplan, Amodei,
  Wattenberg, and Olah}]{elhage2022toy}
Elhage, N.; Hume, T.; Olsson, C.; Schiefer, N.; Henighan, T.; Kravec, S.;
  Hatfield-Dodds, Z.; Lasenby, R.; Drain, D.; Chen, C.; Grosse, R.; McCandlish,
  S.; Kaplan, J.; Amodei, D.; Wattenberg, M.; and Olah, C. 2022.
\newblock Toy Models of Superposition.
\newblock \emph{arXiv preprint arXiv:2209.10652}.

\bibitem[{Elimadi(2026)}]{elimadi2026representational}
Elimadi, A. 2026.
\newblock Representational Simplicity and Circuit Size Dissociate in a
  Threshold-Dependent Way: A Controlled Test via Adversarial Training.
\newblock \emph{arXiv preprint arXiv:2609.35890}.

\bibitem[{Gao et~al.(2024)Gao, Dupr{\'e}~la Tour, Tillman, Goh, Troll, Radford,
  Sutskever, Leike, and Wu}]{gao2024scaling}
Gao, L.; Dupr{\'e}~la Tour, T.; Tillman, H.; Goh, G.; Troll, R.; Radford, A.;
  Sutskever, I.; Leike, J.; and Wu, J. 2024.
\newblock Scaling and Evaluating Sparse Autoencoders.
\newblock \emph{arXiv preprint arXiv:2406.04093}.

\bibitem[{Gorton and Lewis(2025)}]{gorton2025adversarial}
Gorton, L.; and Lewis, O. 2025.
\newblock Adversarial Examples Are Not Bugs, They Are Superposition.
\newblock \emph{arXiv preprint arXiv:2508.17456}.

\bibitem[{Madry et~al.(2018)Madry, Makelov, Schmidt, Tsipras, and
  Vladu}]{madry2018towards}
Madry, A.; Makelov, A.; Schmidt, L.; Tsipras, D.; and Vladu, A. 2018.
\newblock Towards Deep Learning Models Resistant to Adversarial Attacks.
\newblock In \emph{International Conference on Learning Representations}.

\bibitem[{Salman et~al.(2020)Salman, Ilyas, Engstrom, Kapoor, and
  Madry}]{salman2020adversarially}
Salman, H.; Ilyas, A.; Engstrom, L.; Kapoor, A.; and Madry, A. 2020.
\newblock Do Adversarially Robust ImageNet Models Transfer Better?
\newblock In \emph{Advances in Neural Information Processing Systems}.

\bibitem[{Shi et~al.(2026)Shi, Li, Han, and
  Hern{\'a}ndez-Lobato}]{survey2026superposition}
Shi, D.; Li, X.; Han, A.; and Hern{\'a}ndez-Lobato, J.~M. 2026.
\newblock Feature Superposition in Neural Networks: From Theory to Practice.
\newblock \emph{arXiv preprint arXiv:2609.06862}.

\bibitem[{Stevinson et~al.(2025)Stevinson, Prieto, Barsbey, and
  Birdal}]{stevinson2025adversarial}
Stevinson, E.; Prieto, L.; Barsbey, M.; and Birdal, T. 2025.
\newblock Adversarial Attacks Leverage Interference Between Features in
  Superposition.
\newblock \emph{arXiv preprint arXiv:2510.11709}.

\end{thebibliography}

\appendix
\section{Appendix}

\subsection{Scale-control estimands and uncertainty}
For a model's activation rows $X$, the global control uses $sX$ with $s=r_0/r_X$, where $r_X$ is its mean row norm and $r_0$ is the standard-model reference mean in that analysis. Clean and own-training-attack inputs are treated separately for the count. This multiplies every activation by one scalar and preserves angles. Centering and per-channel standardization are different interventions and are not substitutes for this control.

Each model contributes its mean over the registered SAE seeds. The published-condition and rescaled values are separately divided by their standard-model reference means. Ordinary least squares on training $\epsilon$ gives the two slopes and the slope of their paired difference, with residual-based 95\% $t$ intervals. SAE seeds quantify fitting variation; they do not increase the number of independently trained networks. The CIFAR-10 five-run primary has twenty models and eighteen residual degrees of freedom. Each ImageNet series has four checkpoints and two residual degrees of freedom.

The count's published sign is positive and TopK's is negative. An interval including zero does not support either sign. The four registered outcomes distinguish failure to reproduce the published sign, a change under control, a retained sign, and an inconclusive controlled response; they do not establish equality of effects. When the count's positive sign remains under the global control, its registered scale-explanation falsification clause is met.

\subsection{SAE scale correspondence and finite optimization}
\begin{figure}[h]
  \centering
  \includegraphics[width=0.7\linewidth]{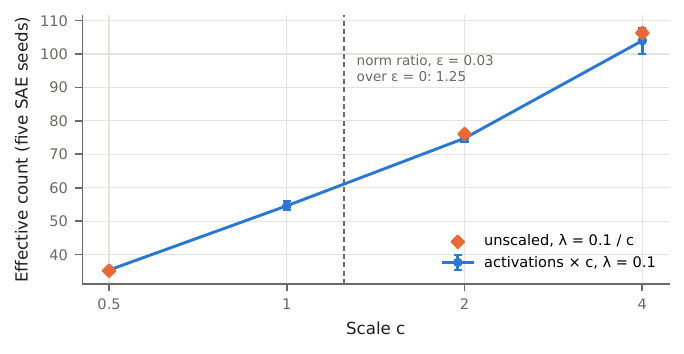}
  \caption{One standard CIFAR-10 model's \texttt{layer4.1} activations multiplied by $c$: the effective count (mean
  $\pm$ one standard deviation over five SAE seeds) against the count on unscaled activations at the penalty $\lambda/c$.
  The dashed line marks the norm ratio between the $\epsilon = 0.03$ and $\epsilon = 0$ models used in the calibration.}
  \label{fig:scale-response}
\end{figure}

For the tied ReLU SAE without decoder bias, scaling both inputs and encoder bias by $c>0$ scales the codes by $c$. Reconstruction error scales by $c^2$ and absolute activity by $c$, giving the registered scale--penalty identity in the main text. Unit activity shares, and hence effective count, agree at corresponding solutions. Separate finite Adam fits need not follow corresponding parameter trajectories. In particular, ordinary bias steps do not automatically scale with the input; this limits reading an objective identity as a guarantee about a fixed optimization budget.

\subsection{Sensitivity analyses and chronology}
The paper-form penalty sensitivity uses twelve models, rather than the twenty-model primary. At $\lambda=0.4$ in the code's averaged units, which corresponds to the penalty as \citet{bereska2025superposition} state it in their paper, the count rise remains and rescaling removes 27.0\% of its normalized slope. The runner regenerated activation tensors and attack random draws; its mean norms differed from the primary measurement's by at most $9\times10^{-8}$ on clean inputs and $1.8\times10^{-4}$ on adversarial inputs. The registered $\lambda=0.1$ result is unchanged.

Mean removal is exploratory and subtracts each model's own mean separately on clean and adversarial activations. Across twenty models it lowers the normalized slope by 25.3\%, while the endpoint increase in count units grows from 265 to 312. These are different estimands because centering changes the baseline as well as the endpoint.

Each model's count is the mean of its counts on clean inputs and on adversarial inputs attacked at its own training $\epsilon$, so the input distribution changes with $\epsilon$ along with the model. Computed on clean inputs alone (exploratory, from the same fits), the normalized slope is $+164.8$ [$+145.3$, $+184.4$] raw and $+148.3$ [$+131.5$, $+165.2$] rescaled, with $\Delta = +16.5$ [$+12.9$, $+20.1$], against the registered $+163.3$, $+147.8$ and $+15.4$; on adversarial inputs alone they are $+161.7$, $+147.3$ and $+14.4$. The rise and its response to the rescale do not depend on the attacked inputs. A comparison with every model attacked at one common radius was not run.

The preliminary ImageNet ResNet-18 series was measured before the cross-series sign rule was fixed. Its dated record precedes classification and discloses that TopK values had been seen when the no-refit decision was made. The late-decline range was large relative to a very small SAE-seed spread, but the endpoint declines were almost equal, so the review before classification required no longer fit. This is a within-series outcome, not a prospective test of a cross-series sign-reversal rule.

\subsection{The toy model: settings and the registered outcome}
The toy follows \citet{gorton2025adversarial}: $h = Wx$ and $\hat{x} = \mathrm{ReLU}(W^\top h + b)$, with $n = 100$ features and $m = 20$ hidden units, $W$ initialized normal with standard deviation $0.01$ and $b$ at zero. Feature density is log-spaced from 1 to 0.1 over 30 grid points, so sparsity $S$ runs from 0 to 0.9. Every model trains for 150{,}000 Adam steps (learning rate $10^{-3}$, batch 1{,}024, no weight decay), with ten restarts per sparsity; at one restart the three arms start from the same weights and see the same inputs.
The adversarial arm's loss is half clean and half attacked, with a one-step $\ell_2$ gradient attack of radius $0.1\|x\|_2$ after Gaussian noise of standard deviation $10^{-4}$. The penalty arm adds $\lambda_S\|W\|_F^2$ to the standard loss; the bias is not penalized. Each $\lambda_S$ is set by bisection on $\log\lambda$ over $[10^{-5}, 10^{-1}]$ until the mean FPD of three tuning models is within 2\% of the adversarial arm's ten-restart mean at that sparsity; the coefficients run from $3.2\times10^{-5}$ to $10^{-4}$. A sparsity enters the comparison only if the penalty arm's ten-restart mean FPD is within 5\% of the adversarial arm's; all 30 pass, with gaps of $-3.2$ to $+1.8$\%.
Vulnerability uses a one-step $\ell_2$ attack of radius 0.1 times the batch's mean input norm, on 100 fresh batches of 1{,}024 inputs: the ratio of attacked to clean reconstruction error, divided by the same arm's ratio at $S = 0$ and the same restart.
The superposition range is the set of sparsities at which the standard arm's mean FPD exceeds 1.1: 26 of 30, $S = 0.27$ to $0.9$. Each readout is averaged per restart over that range, and the arms are compared by Welch 95\% $t$ intervals across the ten restarts. A weight measure is a \emph{scale artifact} when adversarial training reproduces its published fall, the adversarial-minus-penalty difference in vulnerability includes zero or lies above it, and the penalty-minus-standard difference lies below zero. The rule was frozen in the preregistration on October 30, before the adversarial and penalty arms were trained.

\begin{table}[h]
  \centering
  \small
  \setlength{\tabcolsep}{4pt}
  \begin{tabular}{lcc}
    \toprule
    Difference & Estimate & 95\% interval \\
    \midrule
    FPD, adv.\ $-$ std. & $-0.4155$ & $[-0.4217, -0.4092]$ \\
    Interference, adv.\ $-$ std. & $-0.00411$ & $[-0.00419, -0.00403]$ \\
    Vulnerability, adv.\ $-$ pen. & $+0.0167$ & $[+0.0159, +0.0176]$ \\
    Vulnerability, pen.\ $-$ std. & $-0.0422$ & $[-0.0430, -0.0414]$ \\
    \bottomrule
  \end{tabular}
  \caption{The toy's registered differences, averaged over the 26 sparsities in superposition, with Welch intervals across ten restarts (adv.: adversarial; std.: standard; pen.: penalty). FPD and squared-dot interference are each a scale artifact.}
  \label{tab:toy}
\end{table}

Described, not tested: the penalty arm has the lowest mean vulnerability at each of the 26 sparsities. The adversarial arm's is slightly above the standard arm's from $S = 0.47$ to $0.72$, by at most 0.007, and below it from $S = 0.74$ on, by up to 0.077 at $S = 0.9$.

\subsection{The effective count in the toy}
\label{app:toy-count}
\begin{figure}[h]
  \centering
  \includegraphics[width=0.7\linewidth]{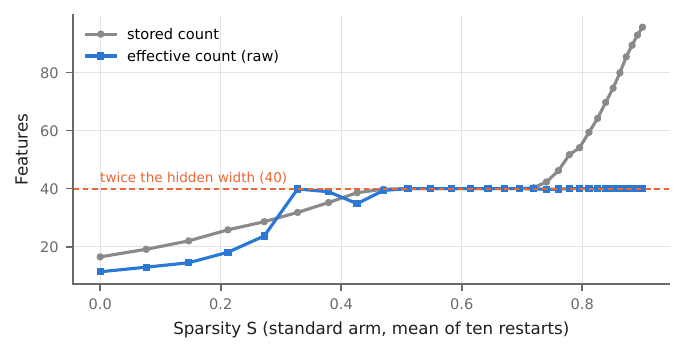}
  \caption{The toy's standard arm: the raw effective count and the stored count across sparsity, means over ten
  restarts. From $S = 0.33$ the count stays near twice the hidden width (39.4 to 40.0, except 38.9 and 34.8 at $S = 0.38$ and $0.43$), while the stored count keeps rising.}
  \label{fig:toy-count}
\end{figure}

The count's registered validation check failed: across the standard arm's 300 models, the Spearman correlation of the raw count with the stored count (the columns of $W$ with norm at least 0.5) is 0.551, against the registered 0.9. The count saturates. From $S = 0.33$ on, 480 of 500 raw fits have exactly 40 of their 200 atoms active, and the mean count stays between 39.4 and 40.0 at all but two sparsities, while the stored count rises from 31.8 to 95.6. Forty is twice the hidden width, consistent with one positive and one negative atom per hidden direction, which a tied ReLU autoencoder needs to reconstruct codes of either sign; we have not tested that reading. The count is therefore not validated as a feature count at this size. Adversarial training lowers it far less than it lowers the stored count: $-0.72$ $[-1.21, -0.24]$ against $-4.69$ $[-5.00, -4.38]$.

\subsection{The TopK error's convergence}
\begin{figure}[h]
  \centering
  \includegraphics[width=0.7\linewidth]{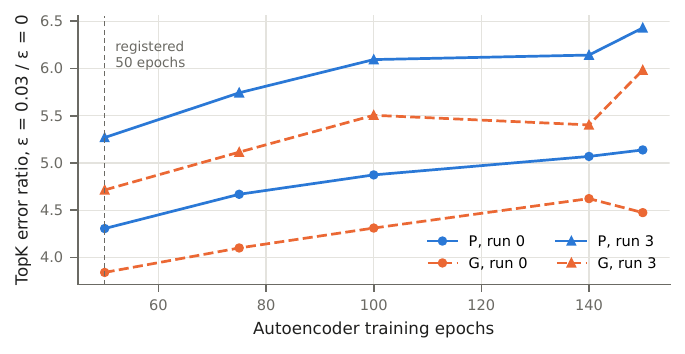}
  \caption{The ratio of the $\epsilon = 0.03$ TopK error to the $\epsilon = 0$ error on the first and fourth training
  runs, refit to 150 epochs; $P$ solid, $G$ dashed. The ratio grows with longer fitting in these refits, so there the registered 50-epoch fits
  understate the rise. The dips in $G$ at epochs 140 and 150 follow brief dead-latent spikes in the $\epsilon = 0$ refits.}
  \label{fig:topk-refit}
\end{figure}

Each TopK fit runs for 50 epochs. Before each TopK outcome was read, we checked whether the fits were equally converged across $\epsilon$. A fit's late decline is the relative fall of its training loss from epoch 41 to epoch 50; the per-$\epsilon$ mean declines are compared by their range, divided by the mean absolute difference between a model's two autoencoder seeds. On the CIFAR-10 models at $k = 16$, that range is 12.3 times the seed spread standardized and 12.1 times rescaled over all twenty models (17.0 and 5.9 on the first three runs), and the $\epsilon = 0$ fits decline most, so a 50-epoch budget understates the rise.
Refits to 150 epochs agree. The ratio of the $\epsilon = 0.03$ error to the $\epsilon = 0$ error grows from 4.31 to 5.14 standardized and from 3.84 to 4.47 rescaled on the first run, and from 5.27 to 6.43 and from 4.71 to 5.98 on the fourth run. Some $\epsilon = 0$ refits pass through a brief dead-latent spike after epoch 115, and each has recovered by epoch 150. In these refits, the rise holds with three times longer autoencoder training, and the registered outcome, ``not reproduced'', does not move toward the published fall. On the ImageNet ResNet-50s the range is 2.6 and 2.2 times the seed spread, so no refit was run.

\subsection{ResNet measurement settings}
\label{app:resnet-settings}

\paragraph{Activations.} The CIFAR-10 models are measured at \texttt{layer4.1} of each CIFAR-10 ResNet-18 on the 10{,}000 test
images in a fixed order (seed 42): 512 channels at 16 positions, so 160{,}000 image $\times$ position rows per input
condition. The ImageNet models are measured at \texttt{layer4} of each ImageNet ResNet on a 10{,}000-image validation subset drawn
with seed 2001: 512 channels at 49 positions for the ResNet-18s, 490{,}000 rows.

\paragraph{Count autoencoder.} As in Bereska et al.'s code: a tied-weight ReLU sparse autoencoder (Xavier-uniform
encoder, zero encoder bias, no decoder bias) with loss $\mathrm{MSE} + \lambda\,\mathrm{mean}|z|$, $\lambda = 0.1$, and a
dictionary four times the channel count (2{,}048 atoms at 512 channels). It is trained with Adam (learning rate
$10^{-3}$, batch 128) on 10{,}000 rows drawn without replacement by the autoencoder's seed, for at most 800 epochs,
stopping after 50 epochs without improvement in the epoch's mean training loss and restoring the best epoch (their
code fixes the patience at 10 and keeps a reference to the live weights; we copy the best state). The count is
$\exp H(p)$, where $p_i$ is atom $i$'s share of the total $|z|$ over all images, summed over positions. Each input
condition uses seeds 1001 and 1002; at $\epsilon = 0$, where adversarial inputs equal clean ones, the adversarial fits
use 1003 and 1004 on the clean activations. A model's count is the mean of its clean and adversarial means. The registered scale test uses
five seeds, 1001--1005.

\paragraph{TopK autoencoder.} Following Gorton and Lewis's Appendix B, and Gao et al.\ where it is silent:
$\hat{x} = W_{\mathrm{dec}}\,\mathrm{TopK}_k(W_{\mathrm{enc}}(x - b_{\mathrm{pre}}) + b_{\mathrm{enc}}) + b_{\mathrm{pre}}$
with $b_{\mathrm{pre}}$ initialized to the per-channel mean, a ReLU on the $k$ kept pre-activations, eight latents per
channel (4{,}096 at 512 channels), a unit-norm decoder, and the AuxK loss on dead latents ($k_{\mathrm{aux}} = 512$,
weight 1). The loss is the squared error scaled by the rows' variance. It is trained with Adam (learning rate
$5\times10^{-4}$, batch 4{,}096) for all 50 epochs, on every clean-input row; the registered 1\% stopping rule
stopped too early, so each fit records the epoch at which it would have stopped and none stops. The error is
$\sum\|x - \hat{x}\|^2 / \sum\|x - \bar{x}\|^2$ over the same rows, the fraction of variance unexplained, which a global
rescale cannot change. $k = 16$ is primary (the ImageNet models also report 8 and 32); each model's error is the mean over seeds
1001 and 1002.

\paragraph{Attacks.} The count's adversarial inputs for a CIFAR-10 model come from its own training attack in Bereska et
al.'s code: $\ell_\infty$ PGD with a random start and 10 steps of size $2/255$, at the model's own $\epsilon$; the
$\epsilon = 0$ models' adversarial inputs equal their clean ones. The robustness readouts use 20-step PGD. On the CIFAR-10 models
it is the same code and step size with 20 steps, at $\ell_\infty$ $\epsilon = 0.03$ for every model, each attack
starting from the same random seed (0); the manipulation check it serves passes, since the $\epsilon = 0.03$ models'
mean PGD-20 accuracy exceeds the $\epsilon = 0$ models' by 37.29 points against the required 20. On the ImageNet ResNet-50s it is the
robustness library's $\ell_2$ attack at $\epsilon = 5$ in $[0, 1]$ pixel space (ImageNet's normalization applied inside
the model): a random start on the $\epsilon$ sphere (seed 0, the same for every model), then 20 steps of size
$2.5\,\epsilon/20 = 0.625$ along the $\ell_2$-normalized gradient of the cross-entropy, each followed by projection onto
the $\epsilon$ ball and clipping to $[0, 1]$; the final iterate is scored.

\subsection{Training-platform control}
\label{app:ncsa-control}
The nine adversarially trained models of the first three runs were trained on a second compute cluster, while the registered $\epsilon = 0$ baseline
(the T4 group) was not. As a platform control, $\epsilon = 0$ models were also trained on that cluster (three, then five) and
used as the baseline in place of the T4 group, with $P$ for the $\epsilon > 0$ models from the registered values, $P$ for the second-cluster models from their own fits,
and $G$ from the rescale to their reference. At three runs, the outcomes are unchanged: the count remains ($R_P = +164.4$
against $+157.9$ with T4) and the TopK error is not reproduced ($R_P = +112.0$ against $+109.0$); the norm ratio is
1.2548 on clean inputs against 1.2508. Refitting the $\epsilon > 0$ models' $P$ values on the same run moves the
count's $R_P$ by 0.67\%, the size of refit repeatability alone (0.45\% mean, 1.18\% max). At five runs the outcomes
again agree ($R_P = +167.8$ for the count, share 0.096 against 0.095; $+117.5$ for the TopK error). No second-cluster model was
refit for 150 epochs: the second cluster's $\epsilon = 0$ fits are the least converged (late decline 0.0839 against 0.0401 at
$\epsilon = 0.03$, standardized), so we judge that longer training would steepen the TopK rise rather than reverse it; this is a diagnostic judgment that no refit tested, and $\Delta$'s size is not
compared between the baselines at 50 epochs.

\subsection{Resumed training on the second cluster}
\label{app:ncsa-segments}
The nine models trained on the second cluster finished 200 epochs under preemption; the logs record 20 process starts and 11 resumes from
checkpoints, every segment at launch commit \texttt{485a936} with TF32 off, on Quadro RTX 6000 and L40S GPUs. Seven
resumes allow the first repeated epoch to be compared with its first run (Table~\ref{tab:resumes}); in five the
train-loss difference lies within the range across the three seeds at that epoch and $\epsilon$. Of the two that
exceed it, one changes GPU model (L40S to Quadro RTX 6000), where GPU-dependent PGD random starts can contribute.
Values are rounded log values, not bitwise comparisons.

\begin{table}[h]
\centering
\small
\setlength{\tabcolsep}{4pt}
\begin{tabular}{lrlrr}
\toprule
Run ($\epsilon$:$i$) & Epoch & GPU change & $|\Delta$loss$|$ & Seed range \\
\midrule
0.03:0 & 161 & none & 0.0000 & 0.0004 \\
0.03:1 & 61 & none & 0.0050 & 0.0042 \\
0.03:2 & 31 & none & 0.0010 & 0.0056 \\
0.02:0 & 31 & none & 0.0020 & 0.0102 \\
0.02:1 & 31 & none & 0.0043 & 0.0102 \\
0.02:2 & 61 & L40S $\to$ RTX 6000 & 0.0030 & 0.0005 \\
0.01:1 & 21 & none & 0.0017 & 0.0388 \\
\bottomrule
\end{tabular}
\caption{Resumed segments whose first completed epoch repeats an epoch logged before the interruption: the absolute
difference in train loss between the two, beside the range across the three training seeds at that epoch and
$\epsilon$. All segments ran on NVIDIA Quadro RTX 6000 GPUs except where a change is shown (from an NVIDIA L40S).}
\label{tab:resumes}
\end{table}

\subsection{Robustness readouts}
\label{app:robustness}
CIFAR-10 models (Table~\ref{tab:robust-b}): every adversarially trained model loses far less accuracy to Gaussian noise than the
$\epsilon = 0$ models and, from $\sigma = 0.1$ on, is also more accurate; at the largest noise accuracy rises with $\epsilon$, in the same order as PGD-20. Noise has
$\ell_2$ norm $\sigma$ times the mean input norm (29.0994), in the $[0, 1]$ pixel space where the PGD radius is
defined, unclipped, with one draw per image (seed 0) shared by every model; values are means over the first three runs.

\begin{table}[h]
\centering
\small
\setlength{\tabcolsep}{3.5pt}
\begin{tabular}{lcccccc}
\toprule
$\epsilon$ & Clean & $\sigma{=}0.05$ & 0.1 & 0.2 & 0.4 & PGD-20 \\
\midrule
0 & 88.95 & 82.90 & 62.95 & 25.72 & 13.73 & 0.00 \\
0.01 & 84.51 & 84.28 & 83.39 & 75.43 & 44.67 & 24.57 \\
0.02 & 80.91 & 80.80 & 80.04 & 73.99 & 50.22 & 34.39 \\
0.03 & 78.15 & 78.14 & 77.33 & 72.38 & 51.73 & 37.29 \\
\bottomrule
\end{tabular}
\caption{CIFAR-10 models: top-1 accuracy (\%) on the 10{,}000 CIFAR-10 test images, mean over the first three runs. PGD-20 is at $\ell_\infty$ $\epsilon = 0.03$ for every model.}
\label{tab:robust-b}
\end{table}

ImageNet: the released ResNet-50s are robust as labeled. Under 20-step $\ell_2$ PGD at $\epsilon = 5$, accuracy is
0.03, 9.36, 24.52 and 29.36\% for the models trained at $\epsilon = 0, 1, 3, 5$, while clean accuracy is 76.22,
70.75, 62.95 and 56.67\%.

\subsection{Code availability}
The code for every analysis in this paper, and the result files behind each number, are at \url{https://github.com/msyvr/superposition-and-adversarial-robustness/tree/arxiv-v2}.

\subsection{Use of AI tools}
The authors used AI coding and writing assistants (Anthropic's Claude and Claude Code, and OpenAI's Codex) to write and test analysis code, to draft documentation, and to draft parts of the text. The authors reviewed all code, checked every number and claim against the committed results, and take full responsibility for the content of the paper.

\end{document}